\documentclass[pmlr]{jmlr}
\usepackage[T1]{fontenc}
\usepackage{lmodern}
\usepackage{booktabs}
\usepackage{xurl}
\usepackage{microtype}
\providecommand{\doi}[1]{doi: \href{https://doi.org/#1}{\nolinkurl{#1}}}

\title[B-Spline Registration for Large Respiratory Motion in Lung CT]{%
  Optimizing Classical Multiresolution B-Spline Registration\titlebreak
  for Large Respiratory Motion in Lung CT (Learn2Breath)}
\author[Liu, Shen, Fu, and Sheng]{%
  \Name{Hengjie Liu\nametag{\textsuperscript{1}}} \Email{hengjie.liu@ucsf.edu}\\
  \Name{Chushu Shen\nametag{\textsuperscript{2,3}}}\\
  \Name{Xinyi Fu\nametag{\textsuperscript{1}}}\\
  \Name{Ke Sheng\nametag{\textsuperscript{1}}} \Email{ke.sheng@ucsf.edu}\\
  \addr \textsuperscript{1}Department of Radiation Oncology, University of California, San Francisco, San~Francisco,~CA,~USA\\
  \addr \textsuperscript{2}Biomedical Imaging Research Institute, Cedars-Sinai Medical Center, Los Angeles, CA, USA\\
  \addr \textsuperscript{3}Department of Bioengineering, University of California, Los Angeles, Los Angeles, CA, USA}

\newif\ifshowstageheadings
\showstageheadingstrue

\begin{document}
\maketitle
\thispagestyle{empty} 

\begin{abstract}
We present our solution to Learn2Breath, the lung CT registration challenge at Learn2Reg 2026.
Our team placed second among 16 teams in the final test phase.
\textbf{Our solution is a straightforward reimplementation of classical multiresolution B-spline registration in PyTorch with GPU acceleration.}
We used CT intensities alone, without segmentation masks or trained segmentation models.
To accommodate large respiratory motion, we optimized the B-spline control points over a five-level image pyramid.
To reduce folding, we introduced a non-diffeomorphic volume (NDV) penalty during the final 100 optimization steps.
We accelerated registration through convergence-based early stopping, caching of image statistics, and an efficient implementation of the NDV loss using tensor slicing.
Our code is available at \url{https://github.com/HengjieLiu/RightPriorDIR}.

\textbf{We further share two lessons we learned about evaluating deformable image registration.}
First, like weakly supervised deep learning methods, optimization-based methods can leverage segmentation labels to achieve high Dice scores.
When segmentation labels are unavailable at test time, one can simply train a segmentation network and use its predictions to guide registration.
We recommend matching the level of supervision when comparing learning-based and optimization-based methods.
We also highlight the risk of circular validation when the same labels are used to guide and evaluate registration, and recommend keeping reference validation labels private.
Second, we found that the folding rate and NDV are relatively easy to suppress through targeted loss functions or postprocessing.
In our experiments, as few as 20 refinement steps brought both metrics close to zero.
However, a fold-free deformation can still exhibit substantial anatomical distortion.
How best to evaluate the anatomical plausibility of such deformations remains an open question.

\end{abstract}

\begin{keywords}
Deformable image registration, lung CT, B-splines, non-diffeomorphic volume, label supervision, registration evaluation
\end{keywords}

\section{Introduction}
\label{sec:introduction}

Deformable image registration (DIR) of inspiratory and expiratory lung CT is challenging because respiratory motion can be large and spatially heterogeneous.
Classical approaches address this problem by searching for correspondences over large displacements \citep{heinrich2015estimating} or optimizing an explicit deformation model from coarse to fine \citep{vishnevskiy2017isotropic}.

In Learn2Breath, the lung CT registration task at Learn2Reg 2026 \citep{hering2023learn2reg,hansen2025learn2reg,learn2breathTask}, the 200 training pairs and 10 validation pairs came from the National Lung Screening Trial (NLST) \citep{nciNLST}, whereas the 200 hidden test pairs came from COPDGene \citep{regan2010copdgene,learn2breathResults}.
The task was to register each expiratory CT to its inspiratory counterpart on a \(224\times 192\times 224\) grid with 1.5-mm isotropic spacing.

To assess the expected shift in respiratory motion, we compared the NLST validation pairs with two public DIR-LAB cohorts, COPDGene (COPD10) \citep{castillo2013copd} and 4DCT \citep{castillo2009framework}.
All ten COPD10 pairs showed substantial lung expansion from expiration to inspiration (\figureref{fig:cohorts}).
Volume changes were smaller in 4DCT.
In NLST, even the direction of change varied across pairs.
\citet{falta2023lung} reported a similar difference in Lung250M-4B.
Mean lung volume change was \(1{,}770 \pm 708\)~mL in COPD10, more than seven times the 247~mL in their manually annotated NLST validation subset.

\begin{figure}[htbp]
\floatconts{fig:cohorts}
  {\caption{Respiratory lung-volume change across three cohorts. Panels (a--c) show paired expiratory (EXP) and inspiratory (INSP) lung volumes for Learn2Breath validation, DIR-LAB 4DCT, and DIR-LAB COPD, respectively (10 cases each). Colored lines connect paired measurements for each case. Black lines connect cohort means. Panels (d) and (e) show the signed volume change (\(\mathrm{INSP}-\mathrm{EXP}\)) in milliliters and as a percentage of EXP volume, respectively. Dots represent individual cases. Boxes show the median and interquartile range (IQR). Whiskers extend to the most extreme observations within 1.5 IQRs of the box edges.}}
  {\includegraphics[width=\linewidth,height=.54\textheight,keepaspectratio]{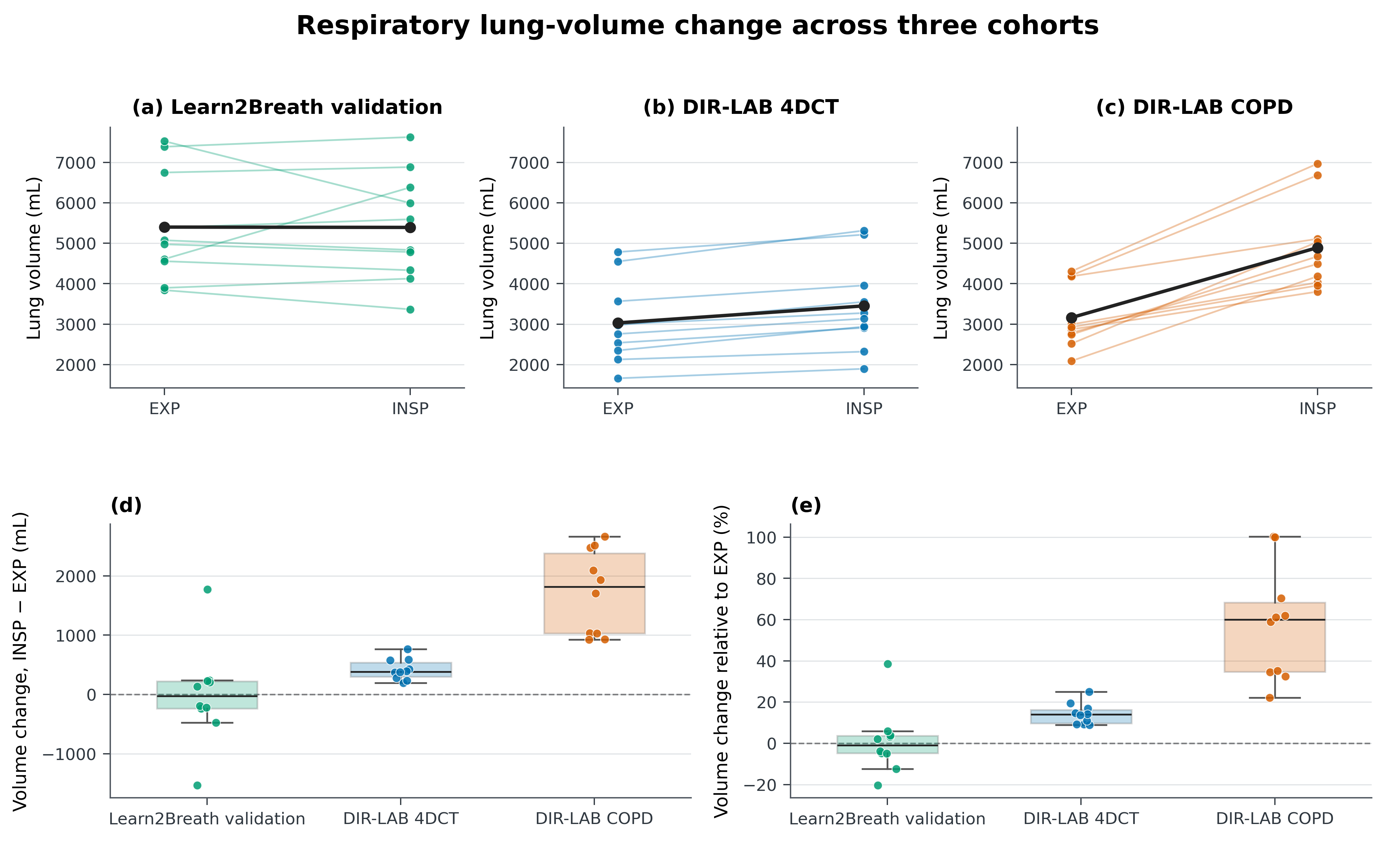}}
\end{figure}

Cohort differences can affect deep learning--based registration.
In brain MRI, \citet{jena2024magic} found that gains from weak supervision diminished on new datasets, and \citet{jena2026lumirage} found that image contrast, resolution, and preprocessing affected zero-shot performance.

In lung CT, \citet{falta2023lung} used the ten COPD10 pairs as the Lung250M-4B test set.
They resampled the scans to 1-mm isotropic spacing and cropped them around the lungs.
With the full training set, test-time instance optimization reduced mean target registration error (TRE) from 6.53 to 4.31~mm for VoxelMorph+ and from 4.47 to 2.26~mm for the keypoint-supervised VoxelMorph++.
When trained on NLST alone, VoxelMorph++ achieved a TRE of 3.30~mm after instance optimization \citep{falta2023lung}.
\citet{honkamaa2024sitreg} trained SITReg without landmark supervision at 2-mm isotropic spacing and reported a TRE of 2.27~mm in expiratory coordinates.

Optimization-based methods achieved lower TREs on COPD10.
Mean TRE was 1.45~mm for corrField and 1.53~mm for deeds \citep{falta2023lung}.
\citet{zeybekoglu2026accessible} reported \(1.41 \pm 0.64\)~mm for the original MATLAB implementation of pTVReg \citep{vishnevskiy2017isotropic} and \(1.29 \pm 0.37\)~mm for their Python reimplementation, the lowest mean TRE in their comparison.
These results, together with the shift from NLST to COPDGene, led us to optimize the deformation directly for each CT pair.

In our recent study \citep{liu2026prior}, we showed that directly optimizing B-spline control points across multiple resolutions (MR-D-BSCP) was competitive for both inter-subject brain MRI registration on OASIS and intra-subject lung CT registration on DIR-LAB 4DCT.
On both datasets, MR-D-BSCP achieved higher registration accuracy than the implicit neural representation (INR) methods we evaluated.
Across 100 OASIS pairs, its mean Dice score (0.810) exceeded the best INR score (0.799) and approached those of two leading learning-based methods, VFA \citep{liu2024vfa} and SITReg \citep{honkamaa2024sitreg}, which achieved Dice scores of 0.822 and 0.825, respectively.
On 4DCT, four-level registration at 1-mm isotropic resolution yielded a mean TRE of 0.917~mm on the native grid, compared with 0.976~mm for the best INR variant, and 0.919~mm for pTVReg.
With GPU acceleration, classical multiresolution B-spline optimization can also be competitive in speed, taking 2--10~s for typical brain MR and lung CT image sizes.

Mean landmark separation before registration was 8.52~mm on 4DCT and 23.46~mm on COPD10 \citep{vishnevskiy2017isotropic}.
To capture these larger displacements, we added a fifth, coarser level and extended our 1-mm comparison to COPD10.
For the 1.5-mm Learn2Breath submission, we accelerated optimization to meet the five-hour limit on a single GPU and added a non-diffeomorphic volume (NDV) penalty during final refinement.
We also share two lessons we learned from the challenge regarding label supervision in DIR benchmarks and the limitations of folding and NDV as measures of anatomical plausibility.

\section{Our Learn2Breath Submission}
\label{sec:our-learn2breath-submission}

\subsection{Multiresolution B-spline registration}
\label{sec:multiresolution-b-spline-registration}

We clipped both CTs to \([-920,-100]\) HU following pTVReg, scaled intensities to \([0,1]\), and initialized all control-point displacements to zero.
For each fixed inspiratory voxel \(p\), we sampled the expiratory CT at \(p + u(p)\) by trilinear interpolation, with \(u(p)\) in voxels.

At each level, we minimized the pTVReg objective \citep{vishnevskiy2017isotropic} over the B-spline control points \citep{liu2026prior},
\begin{equation}
  \label{eq:ptv}
  \mathcal{L}_{\mathrm{pTV}} = \mathcal{L}_{\mathrm{LCC}} + \lambda_{\mathrm{TV}}\,\mathcal{L}_{\mathrm{isoTV}},
\end{equation}
where \(\mathcal{L}_{\mathrm{LCC}}\) sums one minus the local normalized cross-correlation over voxels, weighted by voxel volume.
We used a Gaussian window with \(\sigma = 2.1\)~mm and a minimum width of 0.8 voxels.
We excluded a five-voxel border at full resolution and resampled this support at each level.

For isotropic total variation (\(\mathcal{L}_{\mathrm{isoTV}}\)), we divided forward differences of the control displacements (mm) by the knot spacing (mm) along each axis to obtain the gradient \(G_{i}\) at each control point.
Because the Frobenius norm \(\lVert G_i\rVert_F\) is nondifferentiable at zero, we used the smooth approximation \(\sqrt{\lVert G_i\rVert_F^{2} + 5 \times 10^{-3}}\) and multiplied the sum over control points by the lattice cell volume.
We set \(\lambda_{\mathrm{TV}} = 0.11\) at 1.5-mm resolution.

We smoothed the images before downsampling.
Starting with 16-fold downsampling and a knot spacing of 64 full-resolution voxels (CP64), we halved both the downsampling factor and the knot spacing at each level until we reached CP4 at full resolution (\tableref{tab:schedule}).

Cubic knot insertion along each axis preserved the deformation as we refined the grid.
With our indexing, the coarse coefficients \(C\) and refined coefficients \(C^{f}\) satisfy
\begin{equation}
  \label{eq:knots}
  C^f_{2i} = \frac{C_i + C_{i+1}}{2}, \qquad
  C^f_{2i+1} = \frac{C_i + 6C_{i+1} + C_{i+2}}{8}.
\end{equation}

\begin{table}[htbp]
\floatconts{tab:schedule}
  {\caption{Optimization schedule for the 1.5-mm challenge grid. CP denotes control-point spacing in full-resolution voxels. The final NDV refinement follows the five levels shown here.}}
  {\small
   \begin{tabular}{@{}lccccc@{}}
   \toprule
   \textbf{Control-point spacing} & \textbf{CP64} & \textbf{CP32} & \textbf{CP16} & \textbf{CP8} & \textbf{CP4} \\
   \midrule
   Image downsampling factor & 16 & 8 & 4 & 2 & 1 \\
   Adam learning rate & 0.03 & 0.03 & 0.01 & 0.01 & 0.003 \\
   Maximum updates & 800 & 600 & 400 & 400 & 400 \\
   Minimum updates before checks & 120 & 90 & 60 & 60 & 60 \\
   Window lag (updates) & 50 & 38 & 25 & 25 & 25 \\
   \bottomrule
   \end{tabular}}
\end{table}

\subsection{Final refinement with a non-diffeomorphic volume penalty}
\label{sec:final-refinement-with-a-non-diffeomorphic-volume-penalty}

After fitting the CP4 lattice, we added an NDV penalty to reduce folding.
Starting from the fitted coefficients, we reset Adam and took 100 steps with \(\lambda_{\mathrm{NDV}} = 10^{4}\) and a learning rate of 0.003.
The full objective was
\begin{equation}
  \label{eq:refine}
  \mathcal{L}_{\mathrm{refine}} = \mathcal{L}_{\mathrm{pTV}} + \lambda_{\mathrm{NDV}}\,\mathcal{L}_{\mathrm{NDV}}.
\end{equation}

Following \citet{liu2024jacobian} and the \href{https://github.com/honkamj/SITReg/blob/a665a46a3553b26ade6ff5f57815e5e8ec43a948/src/algorithm/ndv.py}{SITReg implementation} \citep{honkamaa2024sitreg}, we evaluated ten oriented tetrahedral determinants \(d_{t}(p)\) per voxel.
Over the image interior \(\Omega^{\circ}\), excluding a one-voxel border, we used the unnormalized sum
\begin{equation}
  \label{eq:ndv}
  \mathcal{L}_{\mathrm{NDV}} = \frac{1}{12}
  \sum_{p\in\Omega^\circ}\sum_{t=1}^{10}\max\bigl(0,-d_t(p)\bigr).
\end{equation}

\subsection{Computation time and acceleration}
\label{sec:computation-time-and-acceleration}

The challenge allowed five hours on a single GPU for 200 pairs, or 90~s per pair on average \citep{learn2breathTask}.
At each level, we cached the local mean and standard deviation of the fixed CT and reused them at every update.

We reset Adam at each level.
After the minimum number of updates, we checked for convergence every 25 steps.
For each loss, we compared two 25-step windows whose endpoints differed by the lag in \tableref{tab:schedule}.
For earlier and current medians \(b\) and \(a\), we computed \((b - a)/\max(|b|,10^{-8})\).
We stopped the current level when the relative improvement fell below \(5 \times 10^{-5}\) for the total loss and \(2 \times 10^{-5}\) for the correlation loss.
Otherwise, we continued until the next check or the maximum number of updates.

To accelerate the NDV calculation, we used tensor slicing in place of convolutions to compute finite differences.
We added the identity derivatives analytically.
We expanded each \(3\times 3\) determinant into scalar operations to avoid storing a matrix at every voxel.
The implementation and NDV benchmark are publicly available.\footnote{RightPriorDIR, \href{https://github.com/HengjieLiu/RightPriorDIR/tree/main/challenges/learn2breath-2026}{Learn2Breath implementation} and \href{https://github.com/HengjieLiu/RightPriorDIR/blob/main/challenges/learn2breath-2026/NDV.md}{NDV benchmark (NDV.md)}.}

\section{Registration Performance}
\label{sec:registration-performance}

\subsection{Landmark accuracy on the 1-mm DIR-LAB benchmarks}
\label{sec:landmark-accuracy-on-the-1-mm-dir-lab-benchmarks}

We compared MR-D-BSCP with MATLAB pTVReg \citep{vishnevskiy2017isotropic} on the same isotropic 1-mm crops.
We registered T50 to T00 in 4DCT and expiration to inspiration in COPD10.
Each case had 300 landmark pairs \citep{castillo2009framework,castillo2013copd}.
We computed TRE in the native image geometry after rounding each mapped landmark to the nearest voxel.

For MR-D-BSCP, we selected \(\lambda_{\mathrm{TV}} = 0.055\) in a cohort-level sweep on 4DCT and used the same weight on COPD10.
We ran 2,500 Adam updates at a learning rate of 0.001 without NDV refinement.
The four 4DCT levels (CP32 to CP4) received 400, 400, 800, and 900 updates.
The five COPD10 levels received 400, 400, 400, 400, and 900.
On COPD10, pTVReg used cubic image interpolation, an 8-to-4-mm control grid, and a TV weight of 0.11.

\begin{table}[htbp]
\floatconts{tab:landmarks}
  {\caption{Mean landmark TRE (mm) by case at 1-mm resolution. The last two rows give the unweighted mean and sample standard deviation (SD) across the ten case means in each cohort.}}
  {\small
   \begin{tabular}{@{}lcc@{\qquad}lcc@{}}
   \toprule
   \multicolumn{3}{c}{\textbf{DIR-LAB 4DCT}} & \multicolumn{3}{c}{\textbf{DIR-LAB COPD10}} \\
   \cmidrule(r){1-3}\cmidrule(l){4-6}
   Case & pTVReg & MR-D-BSCP & Case & pTVReg & MR-D-BSCP \\
   \midrule
   1 & 0.7671 & 0.7920 & 1 & 0.7130 & 0.7343 \\
   2 & 0.7509 & 0.7804 & 2 & 1.8987 & 3.1162 \\
   3 & 0.9274 & 0.9401 & 3 & 0.7744 & 0.8407 \\
   4 & 1.2657 & 1.2501 & 4 & 0.6754 & 0.7986 \\
   5 & 1.0777 & 1.0934 & 5 & 0.7131 & 0.7671 \\
   6 & 0.8316 & 0.8270 & 6 & 0.6622 & 0.9279 \\
   7 & 0.8061 & 0.7974 & 7 & 0.7542 & 0.7997 \\
   8 & 1.0142 & 0.9975 & 8 & 0.7810 & 0.9721 \\
   9 & 0.9095 & 0.8849 & 9 & 0.6390 & 0.6253 \\
   10 & 0.8410 & 0.8053 & 10 & 0.8498 & 0.9190 \\
   \midrule
   \textbf{Mean} & \textbf{0.9191} & \textbf{0.9168} & \textbf{Mean} & \textbf{0.8461} & \textbf{1.0501} \\
   SD & 0.1607 & 0.1561 & SD & 0.3752 & 0.7331 \\
   \bottomrule
   \end{tabular}}
\end{table}

On 4DCT, mean TRE differed by only 0.0023 mm (\tableref{tab:landmarks}).
On COPD10, pTVReg achieved lower TRE in nine of ten cases.
Case 2 accounted for about 60\% of the mean difference.
Across the other nine cases, pTVReg's mean TRE was 0.09 mm lower.

\subsection{Challenge adaptations at 1.5-mm resolution}
\label{sec:challenge-adaptations-at-1.5-mm-resolution}

We resampled the ten public COPD10 pairs to the Learn2Breath grid (\(224\times 192\times 224\)~voxels, 1.5~mm isotropic).
To assess the five-level schedule, we measured landmark errors after each level, before NDV refinement (\figureref{fig:stages}).

The coarsest level (CP64) reduced mean TRE from 23.36 to 12.4~mm.
TRE fell at every subsequent level in all ten cases, reaching a mean of 1.26~mm at CP4.
Nine cases had a final mean TRE below 1.5~mm.
COPD02 had the largest residual error (2.99~mm).

\begin{figure}[p]
\floatconts{fig:stages}
  {\caption{Stagewise landmark residuals for MR-D-BSCP on COPD10. Each row shows 300 landmark pairs from one case in coronal projection. Expiration-to-inspiration registration used 1.5-mm isotropic voxels without NDV refinement. From left to right, the columns show initial landmark displacements followed by residuals after optimization at control-point spacings of 64, 32, 16, 8, and 4 voxels. The value above each panel is the mean 3D target registration error (TRE) for that case and stage. Both axes show position in millimeters, with ticks every 50 mm. Color encodes 3D vector magnitude, scaled separately for each case before registration and across all cases within each subsequent stage. Mean TRE across all cases decreased from 23.36 mm before registration to 1.26 mm at the finest spacing.}}
  {\begin{minipage}{.485\textheight}
   \centering
   \ifshowstageheadings
     \scriptsize\bfseries
     \makebox[.075\linewidth]{Case}%
     \makebox[.154\linewidth]{Initial}%
     \makebox[.154\linewidth]{CP64}%
     \makebox[.154\linewidth]{CP32}%
     \makebox[.154\linewidth]{CP16}%
     \makebox[.154\linewidth]{CP8}%
     \makebox[.154\linewidth]{CP4}\par\smallskip
   \fi
   \includegraphics[width=\linewidth,height=.655\textheight,keepaspectratio]{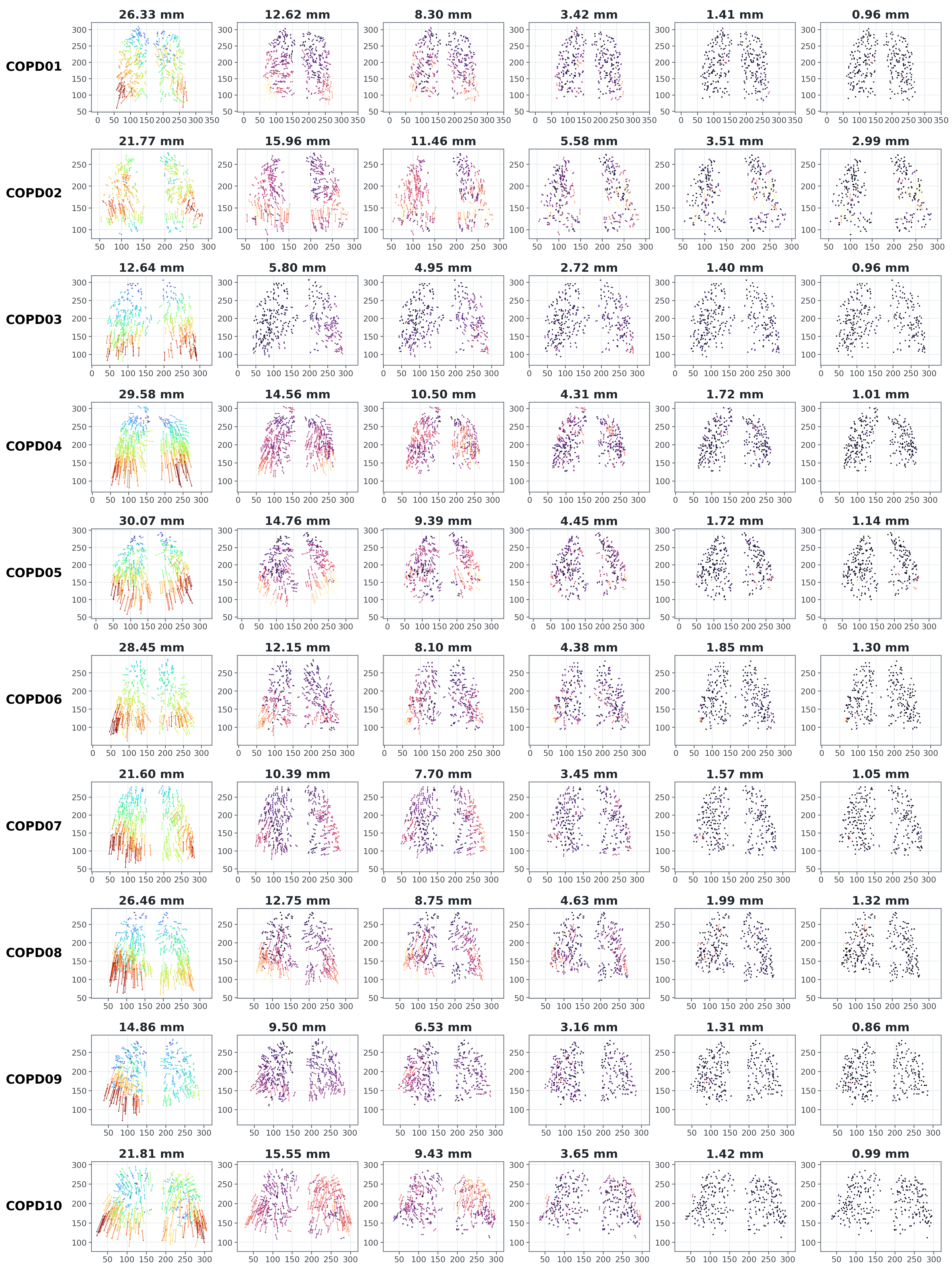}
   \end{minipage}}
\end{figure}

\begin{samepage}
\textbf{NDV refinement.} To assess NDV refinement at 1.5~mm, we compared 0, 20, 50, and 100 refinement steps on the CP4 lattice (\tableref{tab:refinement}).
On COPD10, we measured landmark TRE and raw NDV.
On the ten NLST validation pairs, we measured mean Dice over the five lobes and the folding rate.
We defined the latter as the percentage of interior voxels with a nonpositive Jacobian determinant computed by central differences.
\par
\end{samepage}

\begin{table}[htbp]
\floatconts{tab:refinement}
  {\caption{Effect of NDV refinement at 1.5-mm resolution on ten pairs per cohort. TRE and Dice are means \(\pm\) population SD across 3,000 landmarks and ten pairs, respectively. NDV, folding rate, and elapsed time are means across pairs.}}
  {\footnotesize
   \setlength{\tabcolsep}{3pt}
   \begin{tabular*}{\linewidth}{@{\extracolsep{\fill}}lcccccc@{}}
   \toprule
   & \multicolumn{3}{c}{\textbf{DIR-LAB COPD10}} & \multicolumn{3}{c}{\textbf{NLST validation}} \\
   \cmidrule(lr){2-4}\cmidrule(l){5-7}
   NDV steps & TRE (mm) & NDV (\%) & Time (s) & Lobe Dice & Folding (\%) & Time (s) \\
   \midrule
   0 & \(1.40 \pm 2.17\) & 0.04989 & 22.08 & \(0.9700 \pm 0.0101\) & 0.290861 & 23.23 \\
   20 & \(1.33 \pm 2.11\) & \(3.27 \times 10^{-5}\) & 24.84 & \(0.9718 \pm 0.0107\) & 0.001163 & 28.17 \\
   50 & \(1.31 \pm 2.12\) & \(1.19 \times 10^{-7}\) & 30.55 & \(0.9722 \pm 0.0105\) & 0.000036 & 32.46 \\
   100 (submitted) & \(1.27 \pm 2.08\) & \(4.23 \times 10^{-8}\) & 41.14 & \(0.9724 \pm 0.0104\) & 0.00000961 & 42.51 \\
   \bottomrule
   \end{tabular*}
   \par\smallskip
   \begin{minipage}{\linewidth}\footnotesize
   The zero-step baseline included one extra CP4 update with zero NDV weight. We submitted the 100-step configuration.
   \end{minipage}}
\end{table}

After 20 steps, mean NDV on COPD10 fell from 0.04989\% to 0.0000327\%, and the mean folding rate on NLST fell from 0.290861\% to 0.001163\%.
These first 20 steps accounted for 99.6\% of the reduction in folding achieved with 100 steps.
Across all ten NLST pairs, we counted 272,361, 1,089, 34, and 9 nonpositive determinants at 0, 20, 50, and 100 steps, respectively, excluding a one-voxel border.

From 20 to 50 steps, TRE decreased in all ten COPD10 cases and Dice increased in all ten NLST pairs.
Folding decreased in seven NLST pairs and stayed the same in three.
Extending refinement from 20 to 100 steps reduced mean TRE by 0.06~mm on COPD10 and increased mean lobe Dice by 0.0006 on NLST, at a cost of 14.34~s per NLST pair.

\textbf{Runtime and memory.} In a separate timing experiment, the submitted container took \(39.76 \pm 1.61\)~s per NLST pair (mean \(\pm\) sample SD, range 37.45--42.98~s), less than half the average budget of 90~s per pair.
Optimization took 30.11~s.
The final 100 steps accounted for 20.31~s, or 51\% of the total runtime.

We launched a fresh container per pair on one NVIDIA RTX 6000 Ada GPU (48~GB, PyTorch 2.6.0, CUDA 11.8).
Timing included startup, image loading, registration, and field export.
We excluded the one-time Docker image load and external scoring.
Peak PyTorch memory allocation was 4.58~GiB.

We benchmarked the NDV loss on a dense float32 field at challenge resolution.
After 10 warm-up iterations, we timed 30 forward and backward passes.
The ratio of median runtimes gave a \(1.84\times\) speedup for tensor slicing over the SITReg convolution implementation.
Peak memory allocation fell from 10.76 to 3.09~GiB.

\subsection{Official Learn2Breath results and ranking robustness}
\label{sec:official-learn2breath-results-and-ranking-robustness}

Our CT-only submission (hengjieliu96) scored 78.09 on the 200 hidden COPDGene pairs and ranked second among 16 teams \citep{learn2breathResults}.
The organizers repeated the ranking on 1,000 subject-level bootstrap resamples shared across all teams.
We ranked second in every resample.

\begin{table}[htbp]
\floatconts{tab:ranking}
  {\caption{Official test results for the three highest-ranked teams \citep{learn2breathResults}. The last two columns give the number of teams we significantly outperformed and our score for each metric. Higher Dice, smaller distances, and lower NDV are better.}}
  {\small
   \setlength{\tabcolsep}{4pt}
   \begin{tabular*}{\linewidth}{@{\extracolsep{\fill}}lccccc@{}}
   \toprule
   Metric & jbgeb\_VROC & \textbf{Ours} & vjaouen\_LaTIM & Wins & Score \\
   & (1st) & \textbf{(2nd)} & (3rd) & & \\
   \midrule
   Lobe Dice & 0.9349 & \textbf{0.9443} & 0.9552 & 14 & 0.9375 \\
   Fissure ASD (mm) & 1.9164 & \textbf{3.0156} & 2.2860 & 11 & 0.7500 \\
   Fissure HD95 (mm) & 8.8553 & \textbf{13.3260} & 12.5450 & 12 & 0.8125 \\
   NDV (\%) & 0.0058 & \textbf{0.0000} & 0.1907 & 12 & 0.8125 \\
   Costophrenic ASD (mm) & 1.1607 & \textbf{1.0385} & 0.3602 & 9 & 0.6250 \\
   Costophrenic HD95 (mm) & 4.5915 & \textbf{5.1396} & 2.0351 & 9 & 0.6250 \\
   \midrule
   \textbf{Final score} & 81.09 & \textbf{78.09} & 71.74 & --- & --- \\
   \bottomrule
   \end{tabular*}
   \par\smallskip
   \begin{minipage}{\linewidth}\footnotesize
   ASD denotes average surface distance and HD95 the 95th-percentile Hausdorff distance. The organizers reported raw mean lung NDV to four decimal places.
   \end{minipage}}
\end{table}

For each costophrenic recess, the organizers intersected the caudal 25\% and lateral 40\% of the lung and averaged distances across sides.
For ranking, they subtracted 0.005 percentage points from each subject's NDV within the fixed lung mask and floored the result at zero.
For each metric, \(w\) wins in paired one-sided Wilcoxon signed-rank tests (Holm-adjusted \(p < 0.05\) across 240 comparisons) yielded a score of \((w + 1)/16\).
The organizers averaged the ASD and HD95 scores within each region, then took 100 times the geometric mean of the four scores for the lobes, fissures, costophrenic recesses, and NDV \citep{learn2breathResults}.

Our mean lobe Dice exceeded the winner's by 0.0094, yet our mean fissure HD95 was 4.47~mm higher (\tableref{tab:ranking}).
A local fissure error can increase surface distances while barely changing the overlap of two large lobes.
The third-place team achieved the highest Dice and lowest costophrenic distances using segmentation masks, but had higher lung NDV than the top two teams.

\section{Lesson 1: Label Supervision and Circular Validation}
\label{sec:lesson-1-label-supervision-and-circular-validation}

Deep learning has become increasingly popular in DIR.
Many learning-based methods use segmentation labels for weak supervision during training \citep{hu2018weakly,chen2022transmorph,liu2024vfa}.
In the weakly supervised variant of VoxelMorph \citep{balakrishnan2019voxelmorph}, for example, an auxiliary Dice loss measures overlap between the fixed and warped segmentations.
The network takes only the two images as input during both training and inference.

The benefit of weak supervision depends on how well the learned relationship between image appearance and anatomical labels transfers to new data.
\citet{jena2024magic} showed that weakly supervised networks achieved substantially higher Dice scores than intensity-based optimizers on OASIS.
This advantage disappeared on four other brain MRI datasets with different acquisition, preprocessing, and annotation protocols.

If the image--label relationship generalizes, optimization-based methods can also benefit from training labels.
One can train a segmentation network and use its predictions to guide registration at test time, as in the semantic feature variant of ConvexAdam \citep{siebert2025convexadam}.

Here we show that even a simple mean squared error (MSE) loss on segmentations can substantially improve Dice.
In two validation experiments, we gave FireANTs Greedy \citep{jena2026adaptive} direct access to the reference labels.
We minimized MSE between the fixed and warped scalar label maps, alone or combined with intensity MSE (\appendixref{app:labels}).
We used Dice only for evaluation.

\subsection{Registering lung lobes with label MSE alone}
\label{sec:registering-lung-lobes-with-label-mse-alone}

Learn2Breath validation combined mean lobe Dice with a penalty for folding \citep{learn2breathTask}.
We registered the expiratory lobe maps to the inspiratory maps using one schedule for all ten NLST pairs.
With label MSE alone and no CT intensities, mean lobe Dice reached \(0.9909 \pm 0.0088\) (sample SD).
All ten fields had zero measured folding across the image interior and within the fixed lobes.

\subsection{Combining label and intensity MSE on OASIS}
\label{sec:combining-label-and-intensity-mse-on-oasis}

On 19 Learn2Reg 2021 OASIS validation pairs \citep{hering2023learn2reg}, we compared MRI alone, labels alone, and both together under the same Greedy schedule and smoothing settings (\tableref{tab:oasis}).
For the joint loss, we scaled MRI intensities by 10 and averaged the intensity and label MSE terms (Eq.~\ref{eq:joint}).

\begin{table}[htbp]
\floatconts{tab:oasis}
  {\caption{OASIS validation results for 19 pairs (mean \(\pm\) sample SD). The first three rows compare full-resolution registration inputs. The last two rows show the joint field after downsampling and reconstruction, with and without additional refinement on the submission grid. HD95 is in voxels.}}
  {\small
   \setlength{\tabcolsep}{4pt}
   \begin{tabular*}{\linewidth}{@{\extracolsep{\fill}}lccc@{}}
   \toprule
   Registration input or step & Dice & HD95 & SDlogJ \\
   \midrule
   MRI only & \(0.8011 \pm 0.0316\) & \(2.1602 \pm 0.6217\) & \(0.1077 \pm 0.0055\) \\
   Segmentation only & \(0.9189 \pm 0.0235\) & \(1.6658 \pm 0.6587\) & \(0.0961 \pm 0.0035\) \\
   MRI + segmentation & \(0.9362 \pm 0.0164\) & \(1.2862 \pm 0.5642\) & \(0.1108 \pm 0.0043\) \\
   \midrule
   Resampling only & \(0.8911 \pm 0.0180\) & \(1.6371 \pm 0.4968\) & \(0.1071 \pm 0.0044\) \\
   Refined field (submitted) & \(0.9419 \pm 0.0143\) & \(1.2013 \pm 0.6039\) & \(0.4509 \pm 0.0177\) \\
   \bottomrule
   \end{tabular*}
   \par\smallskip
   \begin{minipage}{\linewidth}\footnotesize
   SDlogJ is the spatial SD of the log of the Jacobian determinant after adding 3 and clipping (\appendixref{app:labels}). The SDs after \(\pm\) describe variation across pairs. For the final row we scored the archived fields locally.
   \end{minipage}}
\end{table}

At full resolution, adding label MSE to intensity MSE improved alignment with little change in SDlogJ.
Mean Dice rose from 0.8011 to 0.9362 and HD95 fell from 2.1602 to 1.2862~voxels, while SDlogJ increased by only 0.0031 (0.1077 to 0.1108).
Label MSE alone also improved Dice over MRI alone (0.9189 vs. 0.8011) and reduced SDlogJ to 0.0961.
The joint loss improved Dice and HD95 over label MSE alone in all 19 pairs.

\textbf{A submission trick.} For OASIS validation, Learn2Reg 2021 required displacement fields at half resolution along each axis (\(80\times 96\times 112\)) \citep{learn2reg2021brain}.
The server upsampled each field to the original grid of \(160\times 192\times 224\) voxels before warping the moving labels and computing the scores.
This resampling reduced Dice for our joint field from 0.9362 to 0.8911.
We therefore refined the half-resolution field using label MSE alone, differentiating through the upsampling step.
Our February 2026 entry ranked first on the public validation leaderboard with a Dice of 0.9419.\footnote{\href{https://learn2reg.grand-challenge.org/evaluation/task-3-validation/leaderboard/}{Learn2Reg 2021 OASIS validation leaderboard} and \href{https://learn2reg.grand-challenge.org/evaluation/96a75fd1-0bbd-4258-a6d4-7f7e18f58a05/}{our February 2026 evaluation}.} Of the 0.0508 increase, 0.0451 recovered the resampling loss, leaving a gain of 0.0057 over the original field.
Refinement raised SDlogJ from 0.1071 to 0.4509.

\subsection{Fair comparisons and independent validation}
\label{sec:fair-comparisons-and-independent-validation}

\textbf{Compare methods under matched supervision.} We can compare learning-based and optimization-based methods directly when neither uses labels.
Comparing a weakly supervised network with an intensity-only optimizer confounds the effect of supervision with the choice of registration method.
We recommend reporting results separately for each level of supervision and incorporating segmentation masks into optimization-based methods as well, when appropriate, to ensure a fair comparison.

\textbf{Keep reference validation labels private.} The same anatomical boundaries guided registration and determined the score in both experiments.
Validation was circular even though we optimized MSE and evaluated Dice.
We recommend keeping reference labels private in future challenges.

\textbf{Combine segmentation overlap with other accuracy metrics.} Segmentation overlap can be an unreliable surrogate for registration accuracy \citep{rohlfing2012similarity}.
Even with labels withheld, perfect lobe overlap can hide misaligned vessels.
Learn2Breath omitted TRE from both validation and test scores \citep{learn2breathResults,learn2breathTask}.
We recommend prioritizing TRE at independent landmarks over lobe Dice.
Across 30 lung CT pairs, \citet{criscuolo2024landmarks} manually verified an average of 1,262 vessel bifurcation matches per pair.

\section{Lesson 2: Folding, NDV, and Anatomical Plausibility}
\label{sec:lesson-2-folding-ndv-and-anatomical-plausibility}

\subsection{Limitations of Current Regularity Metrics}

Deformation regularity is commonly quantified using the folding rate or non-diffeomorphic volume (NDV).
The folding rate is the percentage of voxels with a non-positive Jacobian determinant (\(J\leq 0\)).
NDV quantifies the extent of folding by summing the volumes of inverted tetrahedra.
\citet{liu2024jacobian} showed that NDV can detect local folding missed by the commonly used central-difference approximation of the Jacobian determinant.

We found both metrics relatively easy to suppress through targeted loss functions or postprocessing.
In our experiments, just 20 optimization steps with an NDV penalty reduced the mean folding rate on NLST by 99.6\% and the mean NDV on COPD10 by 99.93\% (\tableref{tab:refinement}).
Alternatively, one can reduce folding through postprocessing by fitting a stationary velocity field to an existing displacement field and integrating it to obtain a new deformation, as implemented in MIR.\footnote{See \href{https://github.com/junyuchen245/MIR/blob/8f7e8a9cd7c2f56fdaa2b68b8059d9782b44181b/src/MIR/models/registration_utils.py\#L331-L418}{\texttt{fit\_warp\_to\_svf} in MIR}.}

Neither metric captures local expansion or compression in fold-free deformations.
The spatial standard deviation of the log Jacobian determinant (SDlogJ) provides additional information by measuring the spatial variability of local volume changes.
However, our OASIS experiments showed that optimizing segmentation MSE alone improved Dice from 0.8011 to 0.9189 while also reducing SDlogJ from 0.1077 to 0.0961 compared with intensity-based registration (\tableref{tab:oasis}).
Both metrics improved even though the segmentation maps provided little information about anatomical correspondence within each labeled structure.

A simple example illustrates how substantial shape distortion can go undetected by all three regularity metrics.
Consider a shear transformation \(\phi(x,y,z)=(x+ky,y,z)\).
Its Jacobian determinant is uniformly 1 for any value of \(k\).
As \(k\) increases, a square can become an arbitrarily skewed parallelogram while the folding rate, NDV, and SDlogJ all remain zero.
Consistent with this observation, \citet{lange2020symmetric} showed that regularizing the singular values of the deformation gradient better preserved anatomical shape than regularizing its determinant alone.

\subsection{Designing Metrics for Anatomical Plausibility}

Even if we could quantify shape distortion accurately, how much distortion should we consider acceptable? The answer depends on the underlying anatomy.
During respiration, adjacent lung lobes can slide past each other, resulting in high shear along pulmonary fissures \citep{amelon2014sliding}.
The same degree of shear within a rib, however, would imply an implausible distortion of the bone.

Several registration methods have already incorporated such region-specific motion patterns into their regularization.
For example, \citet{pace2013adaptive} encouraged continuity of motion in the normal direction while allowing sliding in the tangential direction at tissue interfaces.
In our previous work on head-and-neck CT registration, we introduced the MUSA framework \citep{liu2025musa}, which penalized bending more strongly in bone than in soft tissue.
More recently, \citet{kheil2026sliding} incorporated both local rigidity and sliding constraints into a deep learning-based registration framework.

We suggest extending these anatomical priors to the evaluation of deformation plausibility.
For lung CT registration, for example, one could assess how well a deformation preserves distances between points within each rib and whether the lung remains in contact with the chest wall while allowing physiological sliding along the pleural surface.
Developing evaluation metrics that account for region-specific anatomy and physiological motion remains an open area of investigation.

\section{Conclusion}
\label{sec:conclusion}

We used GPU-accelerated multiresolution B-spline registration with CT intensities alone and placed second among 16 teams in Learn2Breath.
We also shared two lessons we learned along the way about label supervision and the evaluation of anatomical plausibility in DIR.

\acks{This study was funded by NIH R01EB031577.}

\textbf{Disclosure of interests.} The authors have no competing interests to declare that are relevant to this work.

\bibliography{references}

\appendix
\section{Reproducing the Label-Assisted Experiments}
\label{app:labels}

We detail the label-assisted optimization procedures used in our Learn2Breath validation experiments and in our OASIS submission, which ranked first on the Learn2Reg 2021 validation leaderboard.

For both tasks, we used FireANTs Greedy \citep{jena2026adaptive} with identity initialization, compositive Adam, mean squared error, and gradient and warp smoothing parameters of 0.5 and 0.25, respectively.
Each nominal scale divides the full grid dimensions, with a minimum of 32 samples per axis.
Iteration counts below are upper limits.
We represented segmentations as scalar maps.
Consequently, renumbering the labels can change their relative contributions to the loss.
This undesirable dependence on label numbering could be easily eliminated by using one-hot encoding.

\subsection{Learn2Breath validation}
\label{sec:a.1-learn2breath-validation}

The fixed inspiratory and moving expiratory maps retained the original lobe values 8, 16, 32, 64, and 128, with background 0.
We used the released \(224\times 192\times 224\) grid at 1.5 mm and disabled winsorization.
We selected the single schedule with the highest mean validation Dice among eight fixed configurations.
It used a learning rate of 0.2 and up to 100 updates at each scale (32, 16, 8, 4, 2, 1.5, 1).
The first three stages therefore ran on the same \(32^3\) grid.

For scoring, we warped labels with nearest-neighbor interpolation and zero padding.
The local evaluator normalized each sampling coordinate by the axis length minus one and used \texttt{grid\_sample} with \texttt{align\_corners=False}.
We averaged Dice over the five lobes, then over pairs.
For the Jacobian determinant \(J = \det(I + \nabla u)\), we counted voxels with \(J \leq 0\) on the full interior and within the fixed lobe union, excluding a one-voxel border.

\subsection{OASIS full-resolution comparison}
\label{sec:a.2-oasis-full-resolution-comparison}

The 19 affinely aligned MRI pairs had \(160\times 192\times 224\) voxels.
We used scales 2, 1.5, and 1, allowing 200, 200, and 400 updates at a learning rate of 1.0.
For the joint run, the two channels contained MRI intensities multiplied by 10 and scalar labels from 0 to 35.
Averaging over both channels gave
\begin{equation}
  \label{eq:joint}
  \mathcal{L}_{\mathrm{joint}} = \frac{1}{2}
  \bigl(100\,\mathrm{MSE}_{\mathrm{MRI}} + \mathrm{MSE}_{\mathrm{seg}}\bigr).
\end{equation}

Each MSE compares a fixed channel with its warped moving counterpart.
In the single-input runs, we multiplied the unused channel by \(10^{-6}\).
We evaluated all three fields on the original grid.

\subsection{OASIS submission and evaluation}
\label{sec:a.3-oasis-submission-and-evaluation}

We downsampled the joint field to \(80\times 96\times 112\) using quadratic spline interpolation, retaining displacement units in full-resolution voxels.
We configured Adam for 200 updates at a learning rate of 0.01.
At each step we reconstructed the full field by differentiable quadratic spline interpolation and warped the moving scalar labels by trilinear interpolation with border padding.
We used only label MSE for refinement and saved the smaller field in float16.

For scoring, we reconstructed the field with SciPy zoom (order 2) and warped the labels by nearest-neighbor interpolation.
We averaged Dice and HD95 over foreground labels present in both original maps, using unit spacing for HD95.
We computed \(J\) by centered differences, cropped two voxels from each face, and followed the Learn2Reg implementation\footnote{Learn2Reg, \href{https://github.com/MDL-UzL/L2R/blob/88475095e35442087a24439ff34ec09f54bc7dac/evaluation/evaluation.py}{\texttt{evaluation/evaluation.py}} (SDlogJ calculation).} to compute
\begin{equation}
  \label{eq:sdlogj}
  \mathrm{SDlogJ} = \operatorname{SD}_{x}\!\left[
  \log\!\left(\operatorname{clip}\!\left(J(x)+3,10^{-9},10^9\right)\right)\right].
\end{equation}
\equationref{eq:sdlogj} uses the population SD over voxels.
The shift of 3 precedes the logarithm.
Folding depends on the sign of the original determinant before shifting or clipping.

\end{document}